\documentclass[journal]{IEEEtran}
\usepackage{amsmath,amsfonts,amssymb}
\usepackage{algorithmic}
\usepackage{algorithm}
\usepackage{array}
\usepackage[caption=false,font=normalsize,labelfont=sf,textfont=sf]{subfig}
\usepackage{textcomp}
\usepackage{stfloats}
\usepackage{url}
\usepackage{verbatim}
\usepackage{graphicx}
\usepackage{cite}

\usepackage{amssymb}
\usepackage{bbding}
\usepackage{xcolor}
\usepackage{colortbl}
\usepackage{makecell}

\def\ourmodel{RMNet}
\def\ourdataset{RVC5K}
\def\salsuffix{Ref}

\definecolor{revisioncolor}{RGB}{180,30,30}

\def\eg{\emph{e.g.}}
\def\etal{\emph{et al.}}

\def\ie{\emph{i.e.}}
\def\vs{\emph{v.s.}}
\definecolor{indiagreen}{rgb}{0.07, 0.53, 0.03}
\definecolor{mygray}{gray}{.92}

\usepackage{hyperref}
\hypersetup{
colorlinks=true,
linkcolor=red, 
}
\usepackage{multirow}
\usepackage{booktabs}
\begin{document}

\title{Reference-guided Video Camouflaged Object Detection}

\author{Xin~Zhang,~~Keren~Fu,~~and~Qijun~Zhao

\IEEEcompsocitemizethanks{\IEEEcompsocthanksitem 
Manuscript received on February 8, 2026. 
\textit{(Corresponding author: Keren Fu.)}
\IEEEcompsocthanksitem Xin Zhang is with the National Key Laboratory of Fundamental Science on Synthetic Vision, Sichuan University, Chengdu 610065, China. (E-mail: zhangxinchina1314@gmail.com)
\IEEEcompsocthanksitem Keren Fu and Qijun Zhao are
with the College of Computer Science, and
the National Key Laboratory of Fundamental Science on Synthetic Vision,
Sichuan University, Chengdu 610065, China. (E-mail: fkrsuper@scu.edu.cn; qjzhao@scu.edu.cn)\protect
}
}

\markboth{Journal of \LaTeX\ Class Files}%
{Zhang \MakeLowercase{\textit{et al.}}: Bare Demo of IEEEtran.cls for IEEE Journals}

\maketitle

\begin{abstract}
Video camouflaged object detection (VCOD) is severely challenged by the extreme similarity between targets and background, where existing methods relying solely on appearance and motion cues often suffer from ambiguous target definition and limited discriminability. 
To explicitly address this issue, we formulate a new task termed Reference-guided Video Camouflaged Object Detection (Ref-VCOD), which aims to segment a specified camouflaged object with the aid of a small set of referring images providing explicit target semantics.
To support this task, we construct a large-scale benchmark dataset \ourdataset, comprising 129 video sequences across 42 object categories in real-world scenes. 
Moreover, we propose a unified and efficient framework, named \ourmodel, which tightly integrates referring information, motion modeling, and appearance segmentation. Specifically, a referring information generation module produces target-aware guidance features, a reference-guided motion modeling module captures cross-frame motion dependencies under referring supervision, and a reference-motion guided appearance segmentation module jointly exploits both cues for accurate segmentation.
Extensive experiments demonstrate that the proposed Ref-VCOD framework consistently outperforms existing VCOD methods in segmenting specified camouflaged objects and preserving complete target structures, proving that reference information may still be needed beyond existing VCOD methods. 
Meanwhile, our method maintains fast inference speed, making it well-suited for real-world deployment.
The dataset and source code will be publicly available at \url{https://github.com/zhangxin06/RefVCOD}.

\end{abstract}


\section{Introduction}
\IEEEPARstart{C}{AMOUFLAGED} 
object detection (COD) seeks to identify and segment objects deliberately concealed within their surrounding environments by virtue of visual similarities, texture blending, or protective coloration. Owing to its intrinsic difficulty and practical relevance, COD has been extensively studied in applications such as intelligent surveillance~\cite{liu2019concealed}, medical image analysis~\cite{fan2020pra,wu2021jcs,ji2022vps,wu2023medical}, and wildlife monitoring~\cite{lidbetter2020search}. Despite substantial progress on static images, camouflaged targets in real-world scenes often remain difficult to perceive from a single frame due to severe appearance ambiguity.

\begin{figure}[t!]
  \centering
  \includegraphics[width=0.489\textwidth]{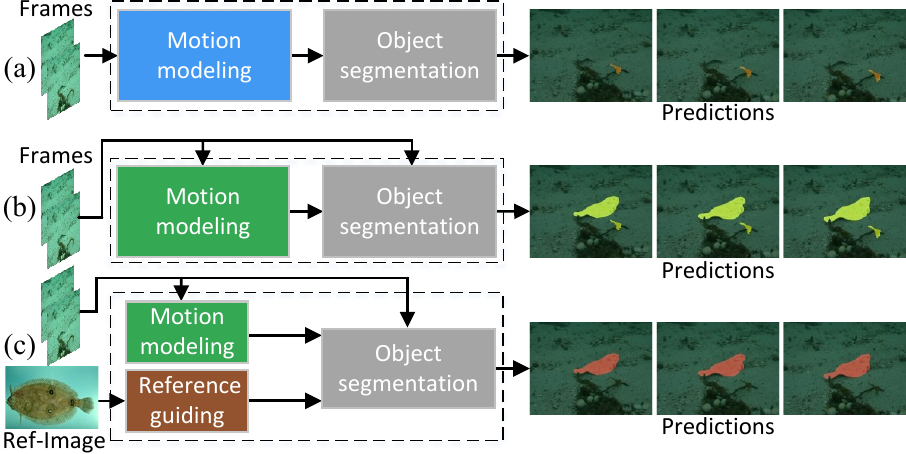}
  \caption{Illustration of conventional VCOD methods (a--b) and our proposed method (c): (a) Directly feeding optical flow maps as input~\cite{lamdouar2020betrayed,yang2021selfsupervised}; (b) Jointly learning motion cues and appearance information~\cite{cheng2022implicit,hui2024implict-explicit,zhang2025emip}; (c) Incorporating reference information to guide video camouflaged object segmentation.}
  \label{fig: figure1}
\end{figure}



To alleviate this limitation, video camouflaged object detection (VCOD) exploits temporal motion cues to disrupt visual camouflage. While motion information can partially reveal hidden targets, existing VCOD methods~\cite{cheng2022implicit,hui2024implict-explicit,zhang2025emip} still face a fundamental yet underexplored challenge: the detection target itself is ambiguously defined. Unlike salient object detection (SOD), which focuses on visually distinctive regions with relatively objective annotations, COD may lack an explicit target specification. Consequently, models relying solely on appearance and motion cues often produce unstable predictions in complex scenes containing multiple visually inconspicuous regions.

This observation motivates the incorporation of explicit target-oriented guidance into the COD paradigm. Recent advances in reference-based segmentation demonstrate that external cues can effectively constrain detection objectives and mitigate task ambiguity. However, language-driven referring expression segmentation or few-shot frameworks are impractical for COD, as camouflaged objects are difficult to describe linguistically and require costly annotations. In contrast, salient object images are readily available and inherently encode category-level semantic and morphological priors, making them a labor-efficient and highly effective form of external guidance. Building on this insight, Zhang \etal~\cite{zhang2025referring} proposed Ref-COD, which leverages salient reference images to guide camouflaged object detection in static scenes. Nevertheless, Ref-COD is limited to the image domain and does not exploit temporal dynamics, which are pivotal for resolving camouflage in videos. 

In this work, we extend reference-guided camouflaged object detection to the video domain and formulate a new task termed Reference-guided Video Camouflaged Object Detection (Ref-VCOD).
As illustrated in Fig.~\ref{fig: figure1}, when the camouflaged target remains nearly static, relying solely on motion cues tends to activate irrelevant moving objects, while naïvely combining motion and appearance further amplifies non-target distractors. By contrast, introducing reference guidance enables target-oriented motion reasoning, leading to more accurate and temporally consistent segmentation. To support systematic evaluation of this novel research task, we construct a large-scale benchmark dataset, termed \ourdataset, comprising 129 real-world video sequences with approximately 5,240 annotated frames spanning 42 object categories, along with a balanced reference image subset.


Furthermore, we propose a reference-driven and computationally efficient VCOD framework, denoted as \ourmodel, which integrates reference guidance, motion modeling, and appearance-based segmentation within a unified and lightweight architecture.
A reference branch extracts semantic priors from salient images, a reference-guided motion modeling module focuses on target-specific temporal dynamics, and a segmentation branch jointly exploits semantic and motion cues. 
Extensive experiments on the \ourdataset~dataset verify that the proposed Ref-VCOD framework achieves a favorable trade-off between accuracy and efficiency. In particular, our method delivers competitive segmentation performance while maintaining fast inference speed, making it more suitable for video-related scenarios.

In conclusion, the main contributions of this paper are summarized as follows:
\begin{itemize}
    \item We formulate a new task, termed Ref-VCOD, which explicitly addresses the target ambiguity inherent in conventional VCOD by introducing reference-based semantic and morphological guidance (\ie, category-level object shape, structural layout, and part configuration extracted from salient reference images).

    \item We construct a large-scale benchmark dataset, \ourdataset, comprising real-world camouflaged videos and corresponding salient reference images, enabling systematic evaluation of reference-guided video camouflaged object detection.

    \item We propose \ourmodel, a efficient reference-driven VCOD framework that achieves a favorable balance between accuracy and inference speed, making it practical for real-world applications.

\end{itemize}

The remainder of this paper is organized as follows. Section~\ref{sec:related_work} reviews related work. Section~\ref{sec:dataset} describes the dataset and its experimental settings. Section~\ref{sec:method} introduces the proposed framework \ourmodel. Section~\ref{sec:exp} presents experimental results and analyses. Section~\ref{sec:discussion} presents discussion and future work, and Section~\ref{sec:conclusion} concludes the paper.

\section{Related Work}\label{sec:related_work}
\subsection{Video Camouflaged Object Detection}
While COD~\cite{Zhou2024decouple,fan2021concealed,Song2025BTDGNet} focuses on identifying camouflaged targets in static images, VCOD leverages temporal cues to expose targets that are difficult to perceive from a single frame.
Early VCOD approaches primarily relied on explicit motion estimation to break camouflage consistency across frames.
Bideau \etal~\cite{bideau2016s} and Lamdouar \etal~\cite{lamdouar2020betrayed} exploited optical flow and frame-difference cues to capture motion irregularities induced by camouflage disruption, enabling the detection of moving camouflaged objects.
However, these methods are highly sensitive to flow estimation errors and temporal noise, and often suffer from error accumulation in complex scenes.

To alleviate these limitations, Cheng \etal~\cite{cheng2022implicit} proposed SLT-Net, which implicitly models temporal motion patterns through spatiotemporal feature learning without explicitly computing optical flow, thereby improving robustness to noisy or ambiguous motion cues.
Building upon this idea, Hui \etal~\cite{hui2024implict-explicit} further integrated implicit motion representations with explicit motion cues, achieving enhanced temporal consistency and more accurate segmentation results.

More recently, Zhang \etal~\cite{zhang2025emip} introduced EMIP, which jointly performs motion estimation and camouflaged object segmentation in a unified framework, allowing mutual reinforcement between motion modeling and detection.
Pang \etal~\cite{Pang2024ZoomNeXt} explored multi-scale feature fusion strategies to enhance representation learning for camouflaged objects, demonstrating that incorporating hierarchical contextual information is beneficial for handling scale variation and complex backgrounds in VCOD.

Despite these advances, existing methods predominantly focus on motion modeling and feature fusion, while the target identity remains implicitly defined. In complex scenes with multiple moving or visually similar objects, motion cues alone are insufficient to determine the intended detection target. Our method addresses this limitation by introducing reference-based semantic and morphological guidance, enabling target-specific motion reasoning and reducing ambiguity.

\subsection{Referring Object Segmentation}
Referring object segmentation (ROS) aims to segment a specific target according to external guidance, such as reference images or natural language expressions. Existing ROS methods mainly fall into two categories: few-shot segmentation (FSS) and referring expression segmentation (RES).
Few-shot segmentation methods typically adopt a two-branch architecture to segment novel classes from limited annotated samples~\cite{zhang2019canet,zhang2020sg,tian2020prior}. While effective for class-level generalization, these methods follow a meta-learning paradigm and are not designed for instance-specific or target-oriented segmentation, which limits their applicability to camouflaged object detection.
Referring expression segmentation utilizes natural language descriptions to guide target segmentation~\cite{luo2020multi,liu2023gres,ding2021vision,wang2022cris}. Despite its flexibility, RES requires fine-grained linguistic annotations, which are costly and impractical for camouflaged objects whose visual attributes are inherently difficult to describe.
Recently, Zhang \etal~\cite{zhang2025referring} introduced the Ref-COD framework, which leverages salient object representations from reference images as external guidance for camouflaged object detection. By anchoring detection to reference-based morphological priors, Ref-COD effectively alleviates target ambiguity and improves segmentation performance in static images. However, Ref-COD is restricted to the image domain and does not exploit temporal dynamics, which are crucial for resolving camouflage in videos.

In contrast, our work extends reference-guided camouflaged object detection to the video domain by formulating a new task, termed Ref-VCOD. Unlike existing ROS and Ref-COD approaches that operate on static images, our method jointly exploits reference information and temporal motion cues to enable target-specific reasoning and robust camouflaged object segmentation in videos.

\begin{figure}[t!]
\begin{center}
\includegraphics[width=0.48\textwidth]{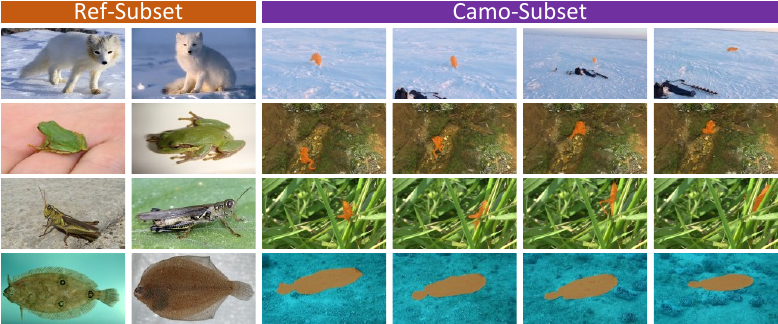}
\end{center}
\caption{Examples from our proposed \ourdataset~dataset. Note that the outlines of camouflaged objects in the camouflage subset are highlighted in orange.}
\label{fig:RefVCOD_examples}
\end{figure}

\section{Dataset Description}\label{sec:dataset}
Existing camouflaged object detection datasets are predominantly designed for either static images or motion-driven video scenarios, and thus fall short in supporting reference-guided reasoning under complex temporal camouflage. To facilitate systematic research on Ref-VCOD, we construct a large-scale benchmark dataset, termed \ourdataset. In the following, we detail the dataset construction pipeline and present a comprehensive statistical analysis.

\subsection{Data Collection and Annotation Pipeline}
The dataset RVC5K is composed of two distinct subsets with different characteristics, namely the camouflage subset (Camo) and the reference subset (Ref). To facilitate a clear understanding, we first elaborate on the composition and specific properties of these two subsets separately.

\paragraph{Camo Subset Construction}
To construct the camouflaged video subset, we first define a unified category space. Existing VCOD research primarily relies on two public datasets, MoCA-mask~\cite{cheng2022implicit} and CAD~\cite{bideau2016s}. Due to the limited scale of available annotated data, our Camo subset is built upon these two datasets. Specifically, extremely rare categories (\eg, orchid mantis and lichen grasshopper) are removed, and visually similar species (\eg, wild goat and markhor, flounder and flatfish) are merged to form a category taxonomy with improved statistical significance and practical relevance.

For categories with more than two video sequences, samples are divided into training and testing sets with a ratio of 2:1. For categories with insufficient samples, all available videos are allocated to the test set, and extra training videos are further collected from publicly accessible platforms (\eg, YouTube) for data supplementation. These additionally collected videos are manually annotated at five-frame intervals, yielding 38 extra video clips, which effectively alleviate the problem of data scarcity in the training set. All collected videos are used strictly for non-commercial academic research purpose in compliance with copyright regulations and fair use principles.

\paragraph{Ref Subset Construction}
After finalizing 42 camouflaged object categories, we construct a corresponding reference image subset for each category. Category names are used as search keywords to collect salient object images from publicly accessible platforms such as Pexels and Unsplash. For each category, 25 reference images (the same as those in \cite{zhang2025referring}) depicting salient objects in natural scenes are collected. All reference images are free of copyright concerns and can be safely used for research purposes. Representative examples are shown in Fig.~\ref{fig:RefVCOD_examples}.

\subsection{Dataset Statistics and Analysis}
\paragraph{Categories and Scale}
\ourdataset~contains 129 video sequences spanning 42 camouflaged object categories. The Camo subset consists of 5,240 annotated frames, while the Ref subset contains 1,050 salient reference images, with 25 images per category.

\begin{figure}[htp]
\begin{center}
\includegraphics[width=0.48\textwidth]{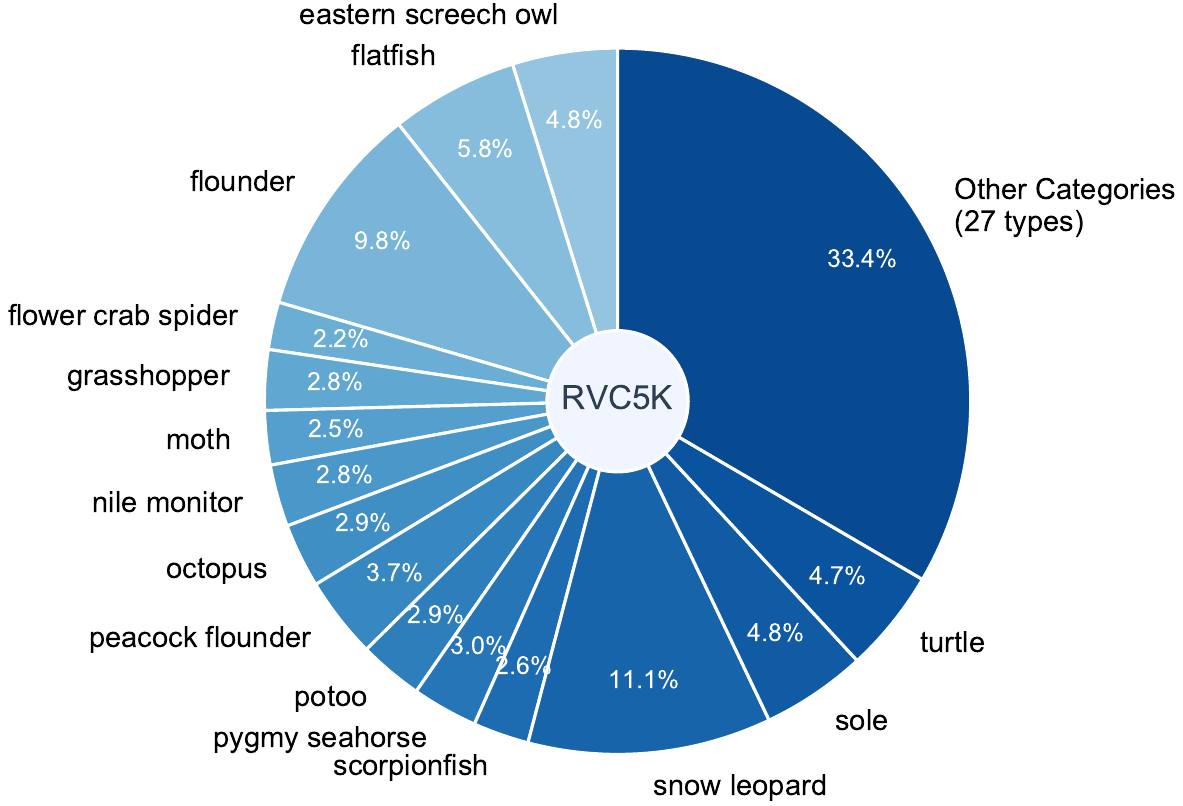}
\end{center}
\caption{Distribution of image counts across 42 camouflaged object categories in our proposed \ourdataset~dataset.}
\label{fig:RefVCOD_dataset_distribution}
\end{figure}

The Camo subset exhibits a pronounced class imbalance, reflecting the natural occurrence of camouflaged objects in real-world scenes, whereas the Ref subset maintains a uniform category distribution. Fig.~\ref{fig:RefVCOD_dataset_distribution} illustrates the frame distribution across categories in the Camo subset. For visualization clarity, categories accounting for less than 2\% of the total samples are grouped into an “Other Categories” class.

Among all camouflaged frames, the “snow leopard” category contains the largest number of samples (584 frames, 11.1\%), while several categories contain fewer samples and are included in the “Other Categories” group. This distribution provides sufficient data for core categories while maintaining broad category coverage.

\begin{figure}[H]
    \centering
    \subfloat{%
        \includegraphics[width=0.499\linewidth]{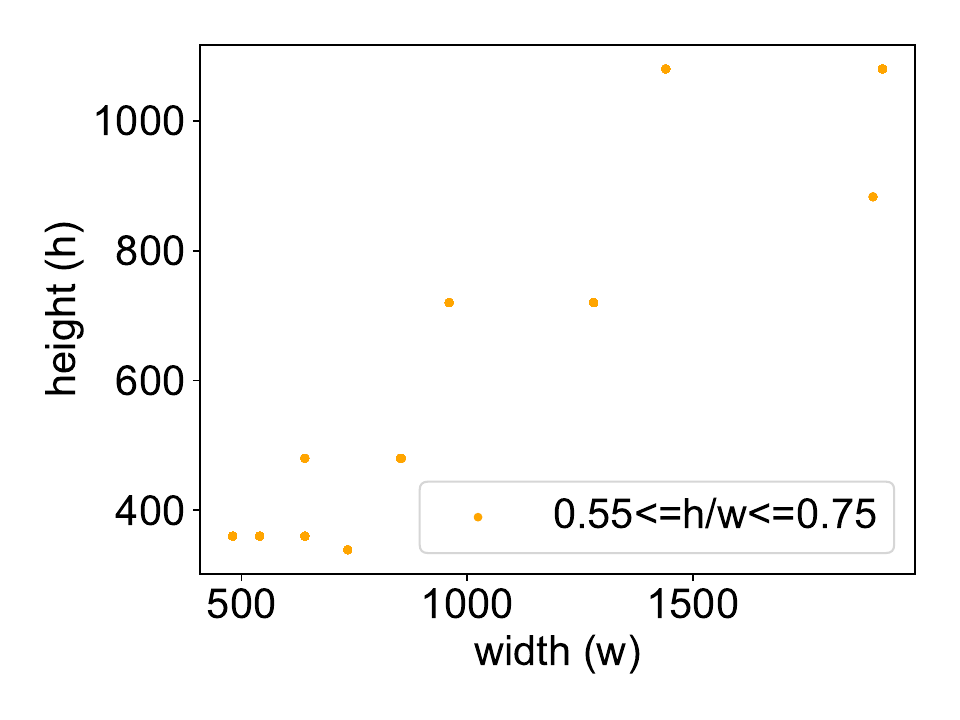}%
        \label{fig:1}%
    }\hfill
    \subfloat{%
        \includegraphics[width=0.499\linewidth]{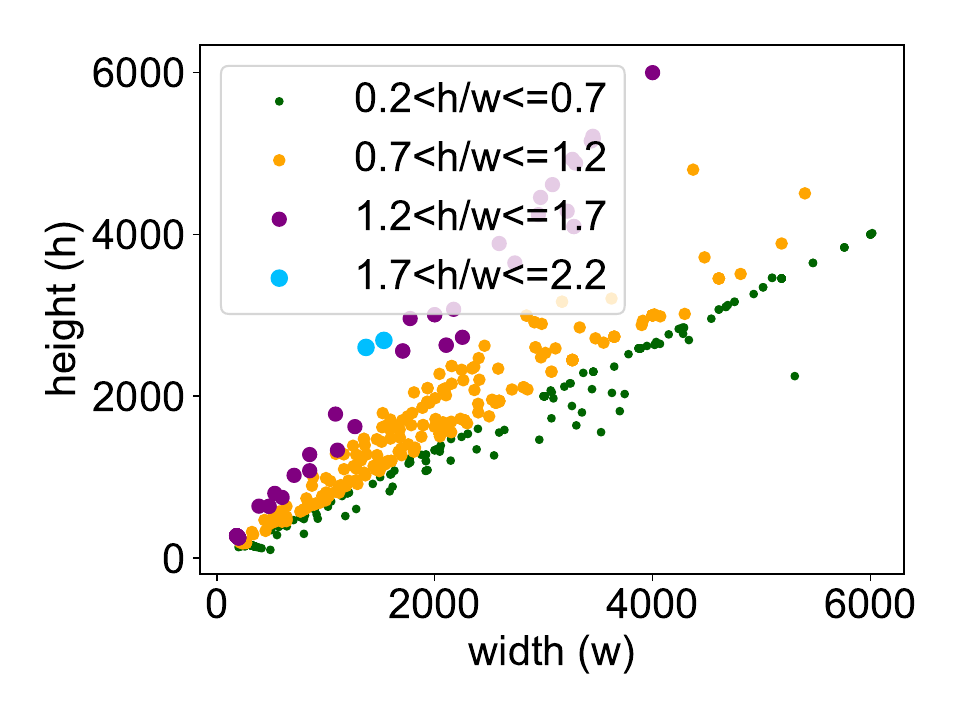}%
        \label{fig:2}%
    }
    \caption{Resolution distributions of Camo-subset (left) and Ref-subset (right).} 
    \label{fig:refvcod_combined} 
\end{figure}

\paragraph{Resolution Distribution}
Fig.~\ref{fig:refvcod_combined} presents the resolution distributions of the Camo and Ref subsets. The Camo subset predominantly consists of videos with resolutions below 1080p, which is consistent with real-world outdoor video capture conditions. In contrast, the Ref subset includes a substantial number of high-resolution images (Full HD and above), offering clearer object boundaries and richer texture details. This complementary design enables the reference branch to learn stable and discriminative category-level appearance representations, facilitating more accurate reference-guided camouflaged object segmentation.

\textbf{Data Splitting Strategy.}  
A unified data splitting protocol is adopted to support Ref-VCOD research. For the Ref subset, 20 images per category are randomly selected for training and the remaining 5 images are used for testing. The Camo subset follows the category-dependent splitting strategy described above, without further subdivision. This protocol ensures balanced reference supervision while preserving sufficient camouflaged data for reliable evaluation.


\begin{figure*}[t!]
\begin{center}
\includegraphics[width=0.998\textwidth]{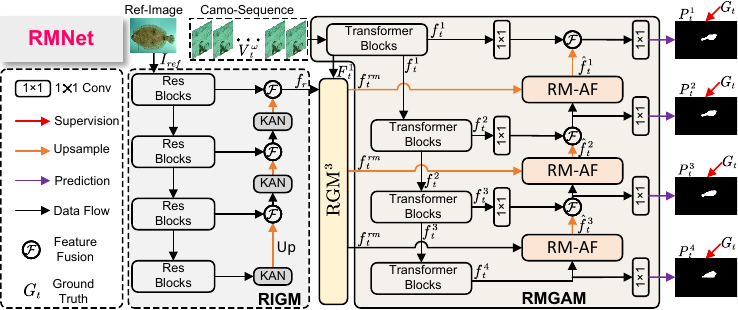}
\end{center}
\caption{Architecture of \ourmodel, which comprises three core components: RIGM, RGM$^3$, and RMGAM. All predictions are supervised by the ground truth.}
\label{fig:refvcod_framework}
\end{figure*}

\section{Proposed Framework}\label{sec:method}
In this section, we first define the Ref-VCOD task and then present the overall architecture of the proposed \ourmodel, along with its key components. 
Motivated by the practical requirement of efficient VCOD, our framework is designed to achieve a favorable balance between detection accuracy and computational efficiency. 
In contrast to existing methods that often rely on computationally intensive temporal modeling, our approach enables fast video inference while maintaining competitive segmentation performance.

\subsection{Task Definition}
In Ref-VCOD, the model takes a reference image $I_{ref}$ and a video clip
$V^{\omega}_{t} = \{I_{t-\omega+1}, \dots, I_{t}\}$ constructed by a sliding window as input.
The goal is to predict a binary segmentation mask
$P_t \in \{0,1\}^{H \times W}$ for each frame $I_t$.

As illustrated in Fig.~\ref{fig:refvcod_framework}, the proposed framework is composed of three key components: Reference Information Generation Module (RIGM), which extracts structured reference appearance semantics; Reference-Guided Motion Modeling Module (RGM\textsuperscript{3}), which performs reference-aware spatiotemporal motion reasoning; Reference-Motion Guided Appearance Modeling (RMGAM), which integrates reference-motion cues with appearance features for final decoding.

\subsection{Reference Information Generation Module}
As shown in Fig.~\ref{fig:refvcod_framework}, RIGM adopts an encoder-decoder architecture to generate task-oriented reference features.
The encoder employs a salient object detection (SOD) network to extract foreground-dominant appearance cues from the reference image, while the decoder transforms them into reference representations better aligned with camouflaged object segmentation.
To achieve lightweight and efficient reference feature extraction, we avoid overly complex encoder-decoder structures and prioritize parameter efficiency in each component.
Thus, following R2CNet \cite{zhang2025referring}, we adopt ICON~\cite{zhuge2022salient} with a ResNet-50 backbone~\cite{he2016deep} as the default encoder due to its strong foreground localization capability.

Additionally, conventional decoders based on convolutional layers or MLPs~\cite{taud2017multilayer} exhibit limited capacity in modeling the complex nonlinear mappings required for fine-grained reference representation reconstruction.
To address this issue, we introduce the Kolmogorov-Arnold Network (KAN)~\cite{shukla2024comprehensive} as the decoder, which is inherently parameter-efficient and computationally lightweight compared to deep MLPs.
According to the Kolmogorov-Arnold representation theorem, any continuous multivariate function can be decomposed into a finite combination of univariate functions.
Unlike MLPs with fixed activations, KAN employs learnable univariate functions, offering enhanced expressiveness and parameter efficiency.
Through layer-wise KAN decoding, RIGM produces the reference feature $f_r$, which encodes both high-level appearance semantics and fine-grained structural details of the target object.

\subsection{Reference-Guided Motion Modeling Module}
Although motion cues can partially break camouflage, video motion is often contaminated by background dynamics, camera motion, or illumination variations.
This motivates a key question: \emph{can reference semantics be leveraged to guide motion modeling toward target-relevant dynamics?}

To this end, we propose the Reference-Guided Motion Modeling Module (RGM\textsuperscript{3}), which explicitly incorporates reference appearance priors into motion reasoning.
Inspired by region-relation-based dynamic aggregation~\cite{te2020edge}, RGM\textsuperscript{3} introduces graph-based relational reasoning to model inter-modal correlations between reference and motion features.
By anchoring motion modeling to reference semantics, RGM\textsuperscript{3} selectively enhances target-related dynamics while suppressing irrelevant motion noise, yielding robust reference-motion features $f^{rm}_t$. We next detail the computational process of $f^{rm}_t$.

\begin{figure*}[b]
\begin{center}
\includegraphics[width=1.0\textwidth]{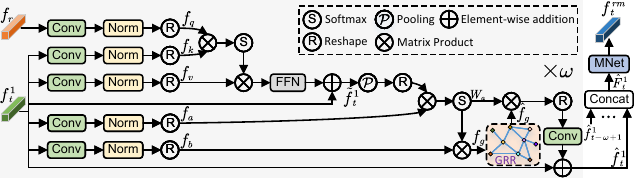}
\end{center}
\caption{Structural details of the proposed Reference-Guided Motion Modeling Module (RGM\textsuperscript{3}). Note that ``GRR'' denotes the Graph Relational Reasoning and ``MNet'' denotes the motion network. Additionally, the notation ``$\times\omega$'' indicates that the operation implemented by the orange-background module is executed $\omega$ times, where each iteration is independently performed between the reference frame and each frame within the $\omega$-sized window.}
\label{fig:refvcod_RGM3}
\end{figure*}

Considering the shared low-level representations between appearance and motion, we reuse the shallow layers of the appearance encoder--this parameter sharing strategy is a key lightweight design that avoids redundant feature extraction and reduces the overall computational cost of the framework.

Specifically, the input video sequence is processed by the initial layers of Res2Net-50 to obtain low-level features: $F^1_t = \{f^1_{t-\omega+1}, \dots, f^1_t\}$.

As illustrated in Fig.~\ref{fig:refvcod_RGM3}, we design a reference-guided motion enhancement structure consisting of three stages:
\emph{reference-motion feature alignment}, \emph{soft-gated enhancement}, and \emph{graph relational reasoning}.
For clarity, we describe the enhancement of the current-frame feature $f^1_t$ using the reference feature $f_r$.

\paragraph{Reference-Motion Feature Alignment}
We apply linear projections followed by reshaping to construct query, key, and value tensors for cross-attention—this simplified cross-attention design avoids the computational complexity of multi-head attention, ensuring efficient feature alignment while maintaining alignment accuracy:

\begin{equation}
\begin{aligned}
    f_q &= \mathrm{R}(f_r W_q), \quad
    f_k = \mathrm{R}(f^1_t W_k), \quad
    f_v = \mathrm{R}(f^1_t W_v), \\
    f_a &= \mathrm{R}(f^1_t W_a), \quad
    f_b = \mathrm{R}(f^1_t W_b).
\end{aligned}
\end{equation}
Here, the query $f_q$ is derived from the reference feature, enforcing reference semantics as the attention prior.
The aligned feature is obtained via cross-attention and a feed-forward network:
\begin{equation}
    \tilde{f}^1_t = \mathrm{FFN}(\mathrm{softmax}(f_q \otimes f_k^\top)) + f^1_t.
\end{equation}

\paragraph{Soft-Gated Enhancement}
To suppress background noise and emphasize target-related dynamics, we compute a soft region-weight map:
\begin{equation}
    W_a = \mathrm{softmax}\big(\mathrm{R}(\mathcal{P}(\tilde{f}^1_t)) \otimes f_a^\top\big),
\end{equation}
where $\mathcal{P}(\cdot)$ denotes adaptive average pooling.

\paragraph{Graph Relational Reasoning}
To capture long-range dependencies among reference-related regions, we project features into the graph domain:
\begin{equation}
    f_g = f_b \otimes W_a^\top.
\end{equation}
Graph convolution is then applied to propagate inter-region relations:
\begin{equation}
    \hat{f}_g = \mathrm{ReLU}((I - A) f_g w_g),
\end{equation}
where $A$ is the adjacency matrix and $w_g$ is the learnable kernel.
The graph-enhanced feature is re-projected to the spatial domain and fused residually:
\begin{equation}
    \hat{f}^1_t = \mathrm{Conv}\big(\mathrm{R}(\hat{f}_g \otimes W_a^\top)\big) + f^1_t.
\end{equation}

Finally, enhanced features from all frames
$\hat{F}^1_t = \{\hat{f}^1_{t-\omega+1}, \dots, \hat{f}^1_t\}$
are concatenated and fed into $\mathtt{MNet}$, which consists of four 3$\times$3$\times$3 3D convolutional layers.
This module aggregates temporal consistency under reference guidance, producing the reference-motion aware feature $f^{rm}_t$ for subsequent decoding while maintaining the lightweight and efficient nature of the framework.

\subsection{Reference-Motion Guided Appearance Fusion}
\begin{figure}[t!]
\begin{center}
\includegraphics[width=0.489\textwidth]{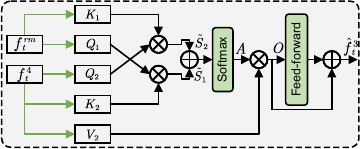}
\end{center}
\caption{Structural details of the proposed RM-AF module.}
\label{fig:refvcod_RMAF}
\end{figure}

For each frame $I_t$, a Res2Net-50 backbone extracts hierarchical appearance features
${f^1_t, f^2_t, f^3_t, f^4_t}$.
As illustrated in Fig.~\ref{fig:refvcod_RMAF}, the proposed Reference-Motion Guided Appearance Fusion (RM-AF) module performs cross-modal semantic alignment and complementary fusion between appearance features and reference-motion features.
This design enables joint modeling of structural appearance cues and reference-guided dynamic information for camouflaged object segmentation.

Taking the highest-level appearance feature $f^4_t$ and the reference-motion feature $f^{rm}_t$ as an example, these representations are generated from heterogeneous pathways, \ie, appearance encoding and reference-guided temporal modeling, respectively, resulting in mismatched feature distributions.
To facilitate reliable cross-modal interaction, both features are first flattened along the spatial dimension and projected into a unified semantic space,
$f^4_t, f^{rm}_t \in \mathbb{R}^{N \times C}$.
The projection is formulated as:
\begin{equation}
\begin{aligned}
Q_1 &= f^{rm}_t W_{Q_1}, \quad K_1 = f^{rm}_t W_{K_1}, \quad
Q_2 &= f^4_t W_{Q_2}, \quad \\
K_2 &= f^4_t W_{K_2}, \quad V_2 = f^4_t W_{V_2},
\end{aligned}
\end{equation}
where $Q_1$ drives reference-motion–aware appearance enhancement, while $Q_2$ enables appearance-guided verification and correction of motion cues.
Compared with standard cross-attention mechanisms that require separate attention branches or repeated fusion stages, this dual query-key design enables bidirectional interaction within a single attention operation, improving both computational efficiency and optimization stability.
Cross-branch attention similarities are computed as:
\begin{equation}
S_1 = Q_1 K_2^\top, \qquad S_2 = Q_2 K_1^\top.
\end{equation}
Specifically, $S_1$ highlights the appearance structures that are consistent with reference-motion cues, while $S_2$ assesses the reliability of motion responses by leveraging appearance-level semantics. Such bidirectional interaction acts as an implicit cross-modal verification mechanism, which effectively alleviates the adverse impacts induced by motion noise.

To stabilize training and smooth attention responses, the similarity matrices are scaled by $\sqrt{d}$:
\begin{equation}
\tilde S_1 = \frac{S_1}{\sqrt{d}}, \qquad
\tilde S_2 = \frac{S_2}{\sqrt{d}}.
\end{equation}
They are then fused to form the final attention map: $S = \tilde S_1 + \tilde S_2$, which emphasizes regions that are simultaneously appearance-consistent and reference-motion aligned.
A row-wise Softmax operation is applied to obtain attention weights: $A = \operatorname{Softmax}(S)$. Using $A$, the appearance value features are aggregated as: $O = A V_2$. Residual connections are introduced to preserve original structural details, followed by a feed-forward network (FFN): $\hat{f}^3_t = \operatorname{FFN}(O) + O$. The resulting feature $\hat{f}^3_t$ encodes appearance structure reinforced by reference prompts and motion cues, yielding more discriminative representations for segmentation.

\paragraph{Hierarchical Decoding}
A top-down hierarchical decoder progressively refines segmentation features by integrating multi-scale appearance representations with reference-motion guidance:

\begin{equation}
\begin{aligned}
    \hat{f}^3_t &= \operatorname{RM\text{-}AF}(f^4_t, f^{rm}_t),\\
    \hat{f}^2_t &= \operatorname{RM\text{-}AF}\big(\mathcal{F}(\operatorname{Conv}(f^3_t), \operatorname{Up}(\hat{f}^3_t)), \operatorname{Up}(f^{rm}_t)\big),\\
    \hat{f}^1_t &= \operatorname{RM\text{-}AF}\big(\mathcal{F}(\operatorname{Conv}(f^2_t), \operatorname{Up}(\hat{f}^2_t)), \operatorname{Up}(f^{rm}_t)\big).
\end{aligned}
\end{equation}

\paragraph{Prediction}
Segmentation predictions are generated at multiple scales to facilitate deep supervision:
\begin{equation}
\begin{aligned}
    P^4_t &= \operatorname{Conv}(f^4_t), \\
    P^3_t &= \operatorname{Conv}\big(\mathcal{F}(\operatorname{Conv}(f^3_t),\operatorname{Up}(\hat{f}^3_t))\big), \\
    P^2_t &= \operatorname{Conv}\big(\mathcal{F}(\operatorname{Conv}(f^2_t),\operatorname{Up}(\hat{f}^2_t))\big), \\
    P^1_t &= \operatorname{Conv}\big(\mathcal{F}(\operatorname{Conv}(f^1_t),\operatorname{Up}(\hat{f}^1_t))\big).
\end{aligned}
\end{equation}
Element-wise addition is employed for feature fusion to achieve stable and efficient feature integration. The impact of alternative fusion strategies is discussed in Section~\ref{sec:feature_fusion}.

In summary, RM-AF injects reference-motion cues into appearance modeling through a dual query-key cross-modal attention mechanism, enabling robust suppression of motion noise and accurate structural localization.
The hierarchical decoder progressively restores spatial resolution and produces multi-level predictions ${P^4_t, P^3_t, P^2_t, P^1_t}$ for supervision.

\subsection{Supervision and Loss Function}


The Ref-VCOD task targets accurate, ground-truth-consistent binary foreground masks, and we adopt a standard VCOD supervision strategy with a hybrid loss function~\cite{21Fan_HybridLoss}, the same as SLT-Net~\cite{cheng2022implicit} and EMIP~\cite{zhang2025emip}. This hybrid loss integrates Binary Cross-Entropy (BCE) loss and Intersection-over-Union (IoU) loss, which jointly ensure high pixel-level classification accuracy and effective spatial overlap between predicted masks and ground truth. Furthermore, an enhanced alignment loss is introduced to reinforce boundary consistency, a critical requirement for camouflaged targets characterized by ambiguous edge information. Accordingly, the overall training objective is formulated as follows:

\begin{equation}
    \mathcal{L} = \mathcal{L}_{\text{IoU}} + \mathcal{L}_{\text{bce}} + \mathcal{L}_{\text{e-loss}},
\end{equation}
where $\mathcal{L}_{\text{IoU}}$ promotes accurate region-level overlap, $\mathcal{L}_{\text{bce}}$ supervises pixel-level classification, and $\mathcal{L}_{\text{e-loss}}$ improves boundary alignment and structural integrity of the predicted masks.

\section{Experimental Results and Analyses}\label{sec:exp}
\subsection{Evaluation Metrics}
To comprehensively evaluate model performance, we adopt a set of widely used metrics in camouflaged object detection, including the structure measure ($S_\alpha$)~\cite{fan2017structure}, weighted F-measure ($F_{\beta}^{w}$)~\cite{margolin2014evaluate}, enhanced-alignment measure ($E_{\phi}$)~\cite{fan2018enhanced}, mean absolute error ($\mathcal{M}$)~\cite{perazzi2012saliency}, as well as the mean Dice coefficient (mDice).
Together, these metrics provide a balanced and reliable assessment from both region-level and boundary-level perspectives.

\subsection{Implementation Details}
Our \ourmodel~is implemented using PyTorch~\cite{paszke2019pytorch} and trained on a single NVIDIA RTX 4090 GPU.
The network is optimized using the Adam optimizer with a cosine annealing learning rate schedule.
The maximum learning rate, minimum learning rate, and total number of training epochs are set to 1$\times$$10^{-5}$, 1$\times$$10^{-6}$, and 20, respectively.
To ensure fair and reproducible comparisons, we strictly follow the training protocols reported in~\cite{cheng2022implicit,hui2024endow}.
Res2Net-50~\cite{gao2019res2net} is adopted as the backbone for feature extraction and initialized with weights pre-trained on the static training split of COD10K~\cite{fan2021concealed}, which contains 3,040 annotated images.
During both training and inference, all input video frames and reference images are uniformly resized to 352$\times$352.

\subsection{Quantitative Evaluation}
\begin{table*}[t!]
\centering
\caption{Comparison of models and their reference-guided counterparts. R2-50: Res2Net-50~\cite{gao2019res2net}; R-50: ResNet-50~\cite{he2016deep}; PVT: Pyramid Vision Transformer~\cite{wang2022pvt}; E-B4: EfficientNet-B4~\cite{tan2019efficientnet}; ViT: Vision Transformer~\cite{dosovitskiy2020image_transformer}. -Ref: the model incorporated with image references consisting of salient objects. The symbol ``\Checkmark'' indicates that reference information is incorporated, while ``--'' denotes the absence of reference information in the corresponding model.}
\tabcolsep=0.21cm
\begin{tabular}{lccccccccccc}
    \toprule
    \multirow{2}{*}{Models} & \multirow{2}{*}{Input} & \multirow{2}{*}{Reference} & \multicolumn{4}{c}{\makebox[0.22\textwidth][c]{\makecell{Attribute}}} & \multicolumn{5}{c}{\makebox[0.18\textwidth][c]{\makecell{Metric}}}\\
    \cmidrule(lr){4-7}
    \cmidrule(lr){8-12}
    & & & Backbone & Params (M) & Macs (G) & Speed (FPS) &
    \makecell{$S_\alpha \uparrow$} & \makecell{$F_{\beta}^{w} \uparrow$} & \makecell{$E_{\phi} \uparrow$} & \makecell{$\mathcal{M} \downarrow$} & \makecell{mDice$\uparrow$} \\
    \midrule
    $\text{R2CNet}_{\text{baseline}}$ & \multirow{2}{*}{Image} & -- & R-50 & 26.89 & 24.30 & 132.17 & 0.689 & 0.450 & 0.757 & 0.040 & 0.480\\
    $\rm \textbf{R2CNet}_{2025}$~\cite{zhang2025referring} &  & \Checkmark & R-50 & 27.15 & 23.36 & 116.44 & 0.698 & 0.480 & 0.800 & 0.038 & 0.509 \\
    \midrule
    $\rm SLT\text{-}Net_{2022}$~\cite{cheng2022implicit} & \multirow{2}{*}{Video} & -- & PVT & 82.38 & 29.65 & 5.71 & 0.712 & 0.493 & 0.772 & 0.036 & 0.514\\
    \textbf{SLT-Net-\salsuffix} &  & \Checkmark & PVT & 115.87 & 109.73 & 4.79 & 0.734 & 0.532 & 0.810 & 0.034 & 0.557 \\
    \midrule
    $\rm ZoomNeXt_{2024}$~\cite{Pang2024ZoomNeXt} & \multirow{2}{*}{Video} & -- & E-B4  & 21.38 & 210.38 & 12.43  & 0.719 & 0.512 & 0.793 & 0.034 & 0.549 \\
    \textbf{ZoomNeXt-\salsuffix} &  & \Checkmark &  E-B4 & 55.59 & 264.67 & 7.23 & 0.743 & 0.551 & 0.841 & 0.030 & 0.573 \\
    \midrule
    $\rm SAM\text{-}PM_{2024}$~\cite{meeran2024sam} & \multirow{2}{*}{Video} & -- & ViT & 313.23 & 1009.16 & 2.26  & 0.733 & 0.527 & 0.805 & 0.034 & 0.551 \\
    \textbf{SAM-PM-\salsuffix} &  & \Checkmark & ViT & 351.47 & 1076.43 & 1.57 & 0.751 & 0.577 & 0.849 & 0.029 & 0.595 \\
    \midrule
    $\rm EMIP_{2025}$~\cite{zhang2025emip} & \multirow{2}{*}{Video} & -- & PVT & 100.86 & 131.32 & 6.70 & 0.715 & 0.521 & 0.773 & 0.036 & 0.540\\
    \textbf{EMIP-\salsuffix} &  & \Checkmark & PVT  & 135.79 & 192.48  & 4.93 & 0.740 & 0.548 & 0.835 & 0.032 & 0.569 \\
    \midrule

    \rowcolor[HTML]{EFEFEF}
    Baseline & \multirow{2}{*}[2pt]{Video} & -- & R2-50 & 31.74 & 20.56 & 68.37 & 0.710 & 0.510 & 0.760 & 0.038 & 0.520 \\
    \rowcolor[HTML]{EFEFEF}
    $\rm \textbf{RMNet}_{ours}$ & & \Checkmark & R2-50 & 68.68 & 96.38 & 21.86  & 0.738 & 0.545 & 0.819 & 0.032 & 0.561 \\

    
    \bottomrule
\end{tabular}
\label{tab:ref_comparison}
\end{table*}

\subsubsection{Comparison with VCOD Baselines}
To quantitatively evaluate the effectiveness of the proposed \ourmodel, we first compare it with a baseline counterpart (RMNet) that is equipped with motion information modeling but does not employ any reference information (degraded into a pure VCOD baseline model).
As reported in Table~\ref{tab:ref_comparison}, the proposed \ourmodel~consistently and significantly outperforms this baseline across all evaluation metrics.
In particular, \ourmodel~achieves an improvement of 2.8\% in structure measure ($\mathcal{S}_{\alpha}$) and a 3.5\% gain in weighted F-measure ($F_{\beta}^{w}$), indicating enhanced structural integrity and more accurate foreground--background discrimination.
Meanwhile, the reduction in MAE further suggests improved pixel-level prediction accuracy and spatial consistency. 

In addition, comparing the proposed Ref-VCOD framework with existing VCOD baselines (i.e., SLT-Net \cite{cheng2022implicit}, ZoomNeXt\cite{Pang2024ZoomNeXt}, SAM-PM\cite{meeran2024sam}, EMIP \cite{zhang2025emip}) in Table~\ref{tab:ref_comparison}, ours even achieves superior performance with a lightweight Res2Net-50 backbone. 
These quantitative improvements clearly demonstrate that relying solely on appearance and motion cues is insufficient to address camouflage ambiguity in complex video scenes. In contrast, introducing reference-guided semantic priors significantly enhances detection robustness and segmentation accuracy, particularly in the presence of severe visual similarity and dynamic background interference.

\subsubsection{Comparison with referring COD model}
To further validate the effectiveness of our proposed strategy, we also evaluate the representative reference-based camouflaged object detection method R2CNet on the RVC5K dataset, with quantitative results reported in Table~\ref{tab:ref_comparison}. 
It can be observed that R2CNet only yields a 0.9\% improvement in the S-measure compared with its baseline model, which is considerably lower than the 2\%–3\% performance gains obtained by other video camouflaged object detection methods when equipped with our reference fusion module.
This confirms that relying only on reference cues without motion modeling is insufficient, demonstrating the effectiveness of our reference-guided module.
Meanwhile, R2CNet achieves the lowest performance on our dataset, significantly worse than other VCOD methods that exploit motion information. This shows that motion cues play a critical role in boosting video camouflaged object detection.
Overall, our framework fusing motion and reference information is more suitable for the Ref-VCOD task.

\subsubsection{Application upon Existing VCOD Methods}
To further examine the generality and extensibility of the proposed Ref-VCOD paradigm, we integrate our reference-guided design into several representative state-of-the-art VCOD methods.
The selected methods are chosen based on their recency, representativeness, and public availability of implementations.
As summarized in Table~\ref{tab:ref_comparison}, all Ref-VCOD–enhanced variants consistently outperform their original counterparts across all evaluation metrics.
Notably, even our lightweight baseline, when augmented with reference guidance, achieves performance comparable to that of advanced VCOD models.
More importantly, the proposed method achieves the highest inference speed (FPS) among all Ref-VCOD models, while maintaining competitive segmentation performance. Although certain methods (\eg, SAM-PM) achieve higher accuracy, they rely on strong supervision such as first-frame ground-truth masks, which introduces additional annotation cost and limits practical applicability. In contrast, our method achieves a favorable trade-off between accuracy and efficiency without requiring extra supervision, making it more suitable for real-world deployment and video-related scenarios. 


These results demonstrate that the effectiveness of Ref-VCOD does not hinge on sophisticated network architectures or heavy backbones.
Instead, the simple introduction of reference information serves as a powerful cue for resolving target ambiguity, thereby significantly boosting the performance of both basic and advanced VCOD frameworks. This consistent performance improvement across heterogeneous architectures indicates that the proposed Ref-VCOD paradigm is model-agnostic and can be seamlessly integrated into existing VCOD frameworks as a general performance booster.

\subsection{Qualitative Evaluation}
\begin{figure}[h]
\begin{center}
\includegraphics[width=0.489\textwidth]{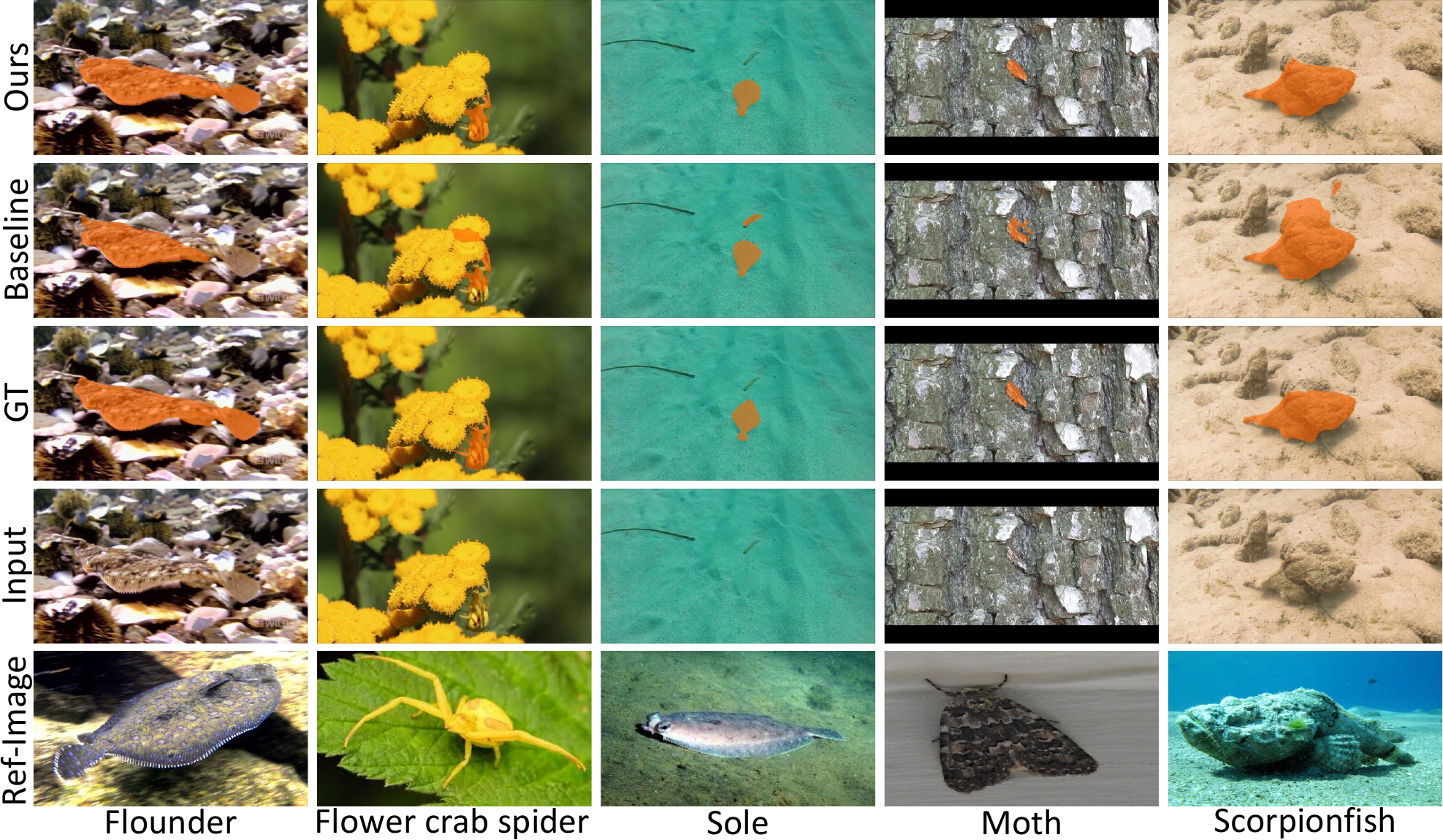}
\end{center}
\vspace{-8pt}
\caption{Visual comparison of segmentation results between our proposed Ref-VCOD method (\ourmodel) and the standard VCOD baseline. The segmentation masks are highlighted in orange.}
\label{fig:refvcod_visual_comparison}
\end{figure}

Fig.~\ref{fig:refvcod_visual_comparison} presents qualitative comparisons between the proposed \ourmodel~and the baseline method.
From the first column (Flounder) to the last column (Scorpionfish), the baseline model exhibits a clear tendency toward \emph{indiscriminate segmentation} in highly camouflaged scenes, where false negatives and false positives often coexist.
For example, in the Flounder scenario, large portions of the camouflaged target are missed, whereas in the Flower crab spider and Sole scenes, background regions with similar textures or colors are incorrectly identified as camouflaged objects.
In contrast, \ourmodel~effectively leverages category-specific semantic cues provided by reference images to guide target-aware segmentation.
As a result, non-target responses are substantially suppressed, and the true camouflaged objects are localized more accurately and consistently.

\begin{figure}[h]
\begin{center}
\includegraphics[width=0.489\textwidth]{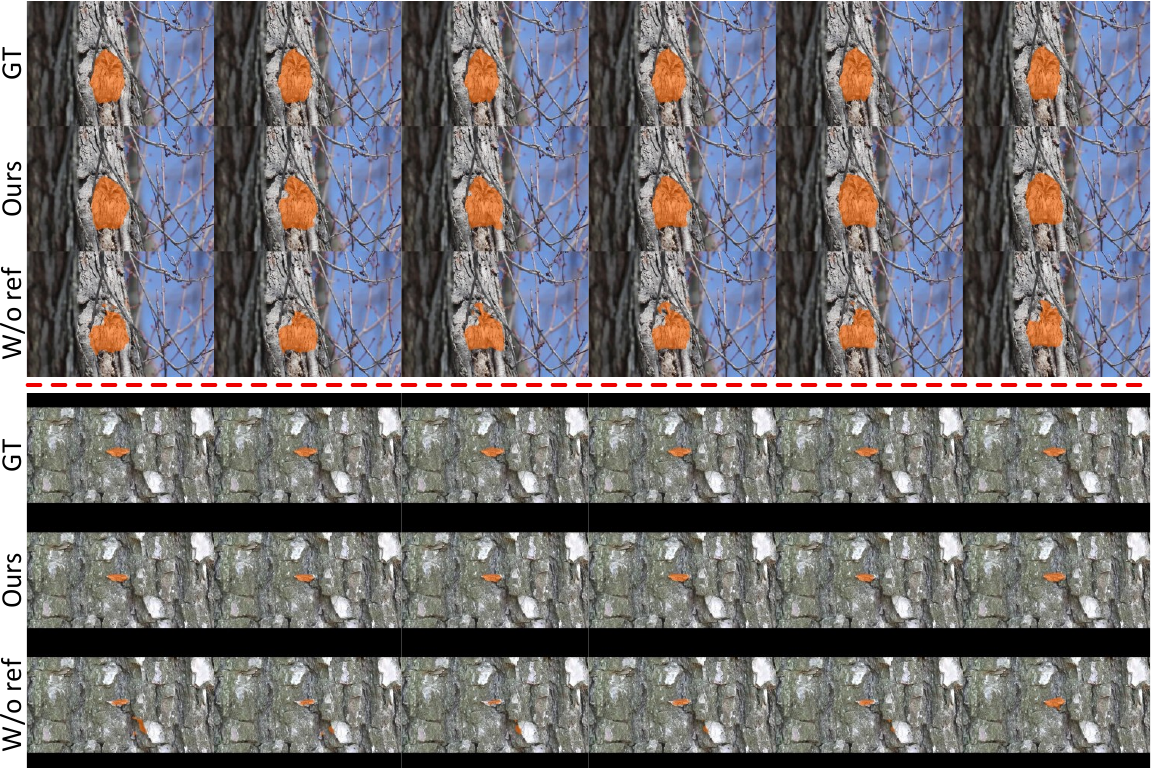}
\end{center}
\vspace{-8pt}
\caption{Visualization comparisons of continuous video frame prediction.}
\label{fig:refvcod_video_comparison}
\end{figure}

Additional visualization results on consecutive video frame prediction are presented in Fig.~\ref{fig:refvcod_video_comparison}, where the proposed framework exhibits superior temporal consistency and prediction accuracy in challenging camouflaged scenarios.

\subsection{Ablation Studies}
\subsubsection{Information incorporation}


To gain deeper insights into the internal working mechanism of the Ref-VCOD framework, we investigate the impact of incorporating motion cues and reference guidance on the performance of the proposed model. 
Quantitative results are presented in Table~\ref{tab:refvcod_components}. It can be observed that the absence of either type of information degrades model performance to varying degrees. Notably, their combination yields the best overall performance, demonstrating strong complementarity between reference-guided motion modeling and reference–motion–appearance fusion for effective Ref-VCOD task.



\begin{table}[h]
    \footnotesize
    \centering
    \caption{Ablation study on the effectiveness of motion and reference information for \ourmodel. ``\Checkmark'' denotes the corresponding information is adopted. Best results are highlighted in bold.}
    \tabcolsep=0.20cm
    \begin{tabular}{c|cc||ccccc}
        \toprule
        \# & motion & reference &
        $\mathcal{S}_\alpha\uparrow$ &$F_\beta^w\uparrow$ & $E_{\phi} \uparrow$ & $\mathcal{M}\downarrow$ & mDice$\uparrow$\\
        \hline
        2 & \Checkmark & - & 0.710 & 0.510 & 0.760 & 0.038 & 0.520  \\
        3 & - & \Checkmark & 0.731 & 0.529 & 0.798 & 0.035 & 0.542 \\
        \rowcolor[HTML]{EFEFEF}
        4 & \Checkmark & \Checkmark &
        \textbf{0.738} & \textbf{0.545} & \textbf{0.819} & \textbf{0.032} & \textbf{0.561}\\
        \bottomrule
    \end{tabular}
    \label{tab:refvcod_components}
\end{table}

\begin{figure}[h]
\begin{center}
\includegraphics[width=0.489\textwidth]{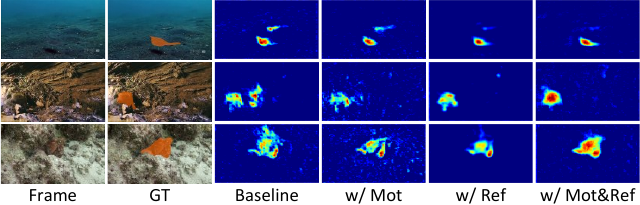}
\end{center}
\caption{Visual comparison of intermediate features among methods with and without reference or motion information guidance.}
\label{fig:refvcod_visual_hot_map}
\end{figure}

To further intuitively validate these observations, we visualize the intermediate features of the model, as shown in Fig.~\ref{fig:refvcod_visual_hot_map}.
Without reference information, the model can roughly highlight camouflaged regions; however, its attention is easily distracted by visually similar background objects, leading to inaccurate and unstable segmentation.
Introducing reference cues effectively constrains the model’s focus to the specified target category, thereby suppressing interference from irrelevant regions.
When motion cues are removed, the model struggles to distinguish target regions from complex and cluttered backgrounds.
By incorporating motion information, the network becomes more sensitive to dynamic regions and is better able to highlight moving objects.
When both reference and motion cues are jointly exploited, the model achieves the most stable and accurate segmentation results, confirming the complementary nature of the two cues. This analysis reveals that reference and motion cues play complementary roles: reference information resolves target ambiguity, while motion cues enhance foreground-background separation, and their joint exploitation leads to the most reliable feature representations.

\subsubsection{KAN \vs~CNN Decoder}


Table~\ref{tab:refvcod_KAN} compares CNN-based and KAN-based decoders within the RIGM module.
The KAN-based decoder achieves a higher mDice score (0.557 vs. 0.549) while reducing inference latency (21.86 FPS vs. 19.57 FPS).
These results suggest that KAN provides a more efficient and expressive decoding mechanism for reference features, enabling better preservation of fine-grained structural information and semantic coherence in camouflaged scenes.

\begin{table}[h]
    \footnotesize
    \centering
    \caption{Ablation experiment on substituting CNN with KAN in the decoding stage of the reference branch.}
    \tabcolsep=0.17cm
    \begin{tabular}{c|cc||cccccc}
        \toprule
        \# & Settings  & Speed (FPS) &
        $\mathcal{S}_\alpha\uparrow$ &$F_\beta^w\uparrow$ & $E_{\phi} \uparrow$ & $\mathcal{M}\downarrow$ & mDice$\uparrow$\\
        \hline
        1 & CNN & 19.57 & 0.733 & 0.536 & 0.810 & 0.035 & 0.549 \\
        \rowcolor[HTML]{EFEFEF}
        2 & KAN & 21.86 & 0.738 & 0.545 & 0.819 & 0.032 & 0.561  \\
        \bottomrule
    \end{tabular}
    \label{tab:refvcod_KAN}
\end{table}

\subsubsection{Multi-Stage Feature Fusion Strategies}\label{sec:feature_fusion}
In existing COD and VCOD frameworks, feature fusion is predominantly realized through either channel-wise concatenation ($\mathcal{F}_{cat}$) or element-wise addition ($\mathcal{F}_{add}$).
To investigate the impact of different fusion strategies, we conduct an ablation study on multi-stage feature fusion schemes adopted in RIGM and RMGAM, as summarized in Table~\ref{tab:refvcod_add_cat}.
When feature concatenation ($\mathcal{F}_{cat}$) is employed in both modules, the model achieves the lowest performance, indicating that simple channel stacking offers limited semantic interaction.
In contrast, replacing concatenation with element-wise addition ($\mathcal{F}_{add}$) in either module consistently improves all evaluation metrics, suggesting that additive fusion enables more effective feature alignment and interaction.
Overall, these results indicate that element-wise addition is a more stable and efficient fusion strategy than concatenation for \ourmodel.

\begin{table}[t!]
    \footnotesize
    \centering
    \caption{Ablation experiments on multi-stage feature fusion strategies in RIGM and RMGAM. $\mathcal{F}_{cat}$: concatenation; $\mathcal{F}_{add}$: element-wise addition.}
    \tabcolsep=0.19cm
    \begin{tabular}{c|cc||cccccc}
        \toprule
        \# & RIGM & RMGAS &
        $\mathcal{S}_\alpha\uparrow$ &$F_\beta^w\uparrow$ & $E_{\phi} \uparrow$ & $\mathcal{M}\downarrow$ & mDice$\uparrow$\\
        \hline
        1 & $\mathcal{F}_{cat}$ & $\mathcal{F}_{cat}$ & 0.733 & 0.533 & 0.792 & 0.036 & 0.546 \\
        2 & $\mathcal{F}_{cat}$ & $\mathcal{F}_{add}$ & 0.737 & 0.537 & 0.816 & 0.034 & 0.554  \\
        3 & $\mathcal{F}_{add}$ & $\mathcal{F}_{cat}$ & 0.736 & 0.539 & 0.821 & 0.034 & 0.557 \\
        \rowcolor[HTML]{EFEFEF}
        4 & $\mathcal{F}_{add}$ & $\mathcal{F}_{add}$ & 0.738 & 0.545 & 0.819 & 0.032 & 0.561  \\
        \bottomrule
    \end{tabular}
    \label{tab:refvcod_add_cat}
\end{table}

\subsubsection{Interaction Strategies in RGM\textsuperscript{3} and RM-AF}

To examine the effectiveness of the proposed interaction mechanisms, we replace the interaction design in RGM\textsuperscript{3} and RM-AF with the conventional QKV linear attention, while keeping all other architectures and training settings unchanged for fair comparison.
As reported in Table~\ref{tab:qkv}, equipping both modules with standard QKV attention results in the lowest performance across all evaluation metrics.
In contrast, incorporating the proposed interaction strategies into both RGM\textsuperscript{3} and RM-AF achieves the best overall results.
These results indicate that the designed interaction mechanisms are more effective than conventional QKV attention in modeling structured, target-specific reference–motion relationships, and that they exhibit strong complementary effects within the proposed Ref-VCOD framework.

\begin{table}[H]
    \footnotesize
    \centering
    \caption{Ablation experiments on interaction strategies in RGM\textsuperscript{3} and RM-AF. QKV denotes conventional multi-head attention.}
    \tabcolsep=0.21cm
    \begin{tabular}{c|cc||cccccc}
        \toprule
        \# & RGM\textsuperscript{3} & RM-AF &
        $\mathcal{S}_\alpha\uparrow$ &$F_\beta^w\uparrow$ & $E_{\phi} \uparrow$ & $\mathcal{M}\downarrow$ & mDice$\uparrow$\\
        \hline
        1 & QKV & QKV & 0.730 & 0.530 & 0.792 & 0.035 & 0.548\\
        2 & Ours  & QKV & 0.732 & 0.534 & 0.809 & 0.034 & 0.550 \\
        \rowcolor[HTML]{EFEFEF}
        3 & Ours & Ours & 0.738 & 0.545 & 0.819 & 0.032 & 0.561 \\
        \bottomrule
    \end{tabular}
    \label{tab:qkv}
\end{table}

\section{Discussion and Future Work}\label{sec:discussion}
This work demonstrates that explicitly introducing reference information fundamentally reshapes video camouflaged object detection into a target-oriented task. Rather than serving as auxiliary semantic cues, reference images provide structural appearance priors that effectively constrain motion reasoning and appearance aggregation over time, enabling more stable and coherent segmentation under severe camouflage. By jointly modeling reference appearance, temporal motion, and visual cues, the proposed framework offers a principled solution to target ambiguity that cannot be adequately addressed by visual information alone.

Nevertheless, our approach relies on the availability of reference images containing salient target instances, and its performance may be affected when references are noisy or partially mismatched. In addition, the current formulation assumes a fixed target throughout a video sequence, leaving multi-target or target-switching scenarios unexplored. Future work may focus on robust reference selection, dynamic reference updating, and more efficient long-term modeling, further extending Ref-VCOD toward broader and more flexible target-conditioned video understanding.

\section{Conclusion}\label{sec:conclusion}
In this paper, we introduce \textbf{Ref-VCOD}, a new task formulation and benchmark for reference-guided camouflaged object detection in videos. 
To support this task, we construct a large-scale real-world dataset, \ourdataset, and propose a unified and computationally efficient framework, \ourmodel, which integrates reference appearance, temporal motion, and visual cues in a coherent manner.
Through the collaborative design of the reference information generation module (RIGM), reference-guided motion modeling module (RGM\textsuperscript{3}), and reference–motion guided appearance modeling module (RMGAM), our approach effectively transfers target-specific knowledge from reference images to challenging video camouflage scenarios. 
Extensive experiments demonstrate that our approach achieves competitive segmentation performance. 
More importantly, it maintains fast inference speed and a favorable balance between accuracy and computational efficiency, making it well-suited for real-world deployment scenarios.
Overall, Ref-VCOD provides a practical and scalable solution for resolving target ambiguity in video camouflage tasks, and offers a new perspective on condition-driven video understanding. 
We hope this work can inspire future research toward efficient and robust video perception systems.

\bibliographystyle{IEEEtran}
\bibliography{main}

@String(PAMI = {IEEE Trans. Pattern Anal. Mach. Intell.})

@String(CVPR= {IEEE Conf. Comput. Vis. Pattern Recog.})

@String(ICCV= {Int. Conf. Comput. Vis.})

@String(ECCV= {Eur. Conf. Comput. Vis.})

@String(NIPS= {Adv. Neural Inform. Process. Syst.})

@String(TIP  = {IEEE Trans. Image Process.})

@String(TMM  = {IEEE Trans. Multimedia})

@String(ACCV  = {ACCV})

@String(CVM = {Computational Visual Media})

@String(PAMI  = {IEEE TPAMI})

@String(CVPR  = {CVPR})

@String(ICCV  = {ICCV})

@String(ECCV  = {ECCV})

@String(NIPS  = {NeurIPS})

@String(TIP   = {IEEE TIP})

@String(TMM   =	{IEEE TMM})

@String(ICML = {ICML})

@inproceedings{meeran2024sam,
  title={SAM-PM: Enhancing Video Camouflaged Object Detection using Spatio-Temporal Attention},
  author={Meeran, Muhammad Nawfal and Mantha, Bhanu Pratyush and others},
  booktitle=CVPR,
  pages={1857--1866},
  year={2024}
}

@article{ji2022vps,
  title={Video polyp segmentation: A deep learning perspective},
  author={Ji, Ge-Peng and Xiao, Guobao and Chou, Yu-Cheng and Fan, Deng-Ping and Zhao, Kai and Chen, Geng and Van Gool, Luc},
  journal={MIR},
  pages={531–549},
  year={2022},
  volume={19},
  number={6},
  publisher={Springer}
}

@inproceedings{wang2022cris,
  title={Cris: Clip-driven referring image segmentation},
  author={Wang, Zhaoqing and Lu, Yu and Li, Qiang and Tao, Xunqiang and Guo, Yandong and Gong, Mingming and Liu, Tongliang},
  booktitle=CVPR,
  pages={11686--11695},
  year={2022}
}

@article{zhang2020sg,
  title={Sg-one: Similarity guidance network for one-shot semantic segmentation},
  author={Zhang, Xiaolin and Wei, Yunchao and Yang, Yi and Huang, Thomas S},
  journal={IEEE transactions on cybernetics},
  volume={50},
  number={9},
  pages={3855--3865},
  year={2020},
  publisher={IEEE}
}

@article{tian2020prior,
  title={Prior guided feature enrichment network for few-shot segmentation},
  author={Tian, Zhuotao and Zhao, Hengshuang and Shu, Michelle and Yang, Zhicheng and Li, Ruiyu and Jia, Jiaya},
  journal=PAMI,
  volume={44},
  number={2},
  pages={1050--1065},
  year={2020},
  publisher={IEEE}
}

@inproceedings{zhang2019canet,
  title={Canet: Class-agnostic segmentation networks with iterative refinement and attentive few-shot learning},
  author={Zhang, Chi and Lin, Guosheng and Liu, Fayao and Yao, Rui and Shen, Chunhua},
  booktitle=CVPR,
  pages={5217--5226},
  year={2019}
}

@inproceedings{hui2024endow,
  title={Endow SAM with Keen Eyes: Temporal-spatial Prompt Learning for Video Camouflaged Object Detection},
  author={Hui, Wenjun and Zhu, Zhenfeng and Zheng, Shuai and Zhao, Yao},
  booktitle=CVPR,
  pages={19058--19067},
  year={2024}
}

@inproceedings{liu2023gres,
  title={Gres: Generalized referring expression segmentation},
  author={Liu, Chang and Ding, Henghui and Jiang, Xudong},
  booktitle=CVPR,
  pages={23592--23601},
  year={2023}
}

@inproceedings{ding2021vision,
  title={Vision-language transformer and query generation for referring segmentation},
  author={Ding, Henghui and Liu, Chang and Wang, Suchen and Jiang, Xudong},
  booktitle=ICCV,
  pages={16321--16330},
  year={2021}
}

@inproceedings{luo2020multi,
  title={Multi-task collaborative network for joint referring expression comprehension and segmentation},
  author={Luo, Gen and Zhou, Yiyi and Sun, Xiaoshuai and Cao, Liujuan and Wu, Chenglin and Deng, Cheng and Ji, Rongrong},
  booktitle=CVPR,
  pages={10034--10043},
  year={2020}
}

@article{wu2021jcs,
  title={Jcs: An explainable covid-19 diagnosis system by joint classification and segmentation},
  author={Wu, Yu-Huan and Gao, Shang-Hua and Mei, Jie and Xu, Jun and Fan, Deng-Ping and Zhang, Rong-Guo and Cheng, Ming-Ming},
  journal=TIP,
  volume={30},
  pages={3113--3126},
  year={2021},
  publisher={IEEE}
}

@inproceedings{perazzi2012saliency,
  title={Saliency filters: Contrast based filtering for salient region detection},
  author={Perazzi, Federico and Kr{\"a}henb{\"u}hl, Philipp and Pritch, Yael and Hornung, Alexander},
  booktitle=CVPR,
  pages={733--740},
  year={2012},
  organization={IEEE}
}

@ARTICLE{hui2024implict-explicit,
  author={Hui, Wenjun and Zhu, Zhenfeng and Gu, Guanghua and Liu, Meiqin and Zhao, Yao},
  journal=TMM, 
  title={Implicit-explicit Motion Learning for Video Camouflaged Object Detection}, 
  year={2024},
  pages={1-9},
  doi={10.1109/TMM.2024.3361170}}

@inproceedings{he2016deep,
  title={Deep residual learning for image recognition},
  author={He, Kaiming and Zhang, Xiangyu and Ren, Shaoqing and Sun, Jian},
  booktitle=CVPR,
  pages={770--778},
  year={2016}
}

@article{zhuge2022salient,
  title={Salient object detection via integrity learning},
  author={Zhuge, Mingchen and Fan, Deng-Ping and Liu, Nian and Zhang, Dingwen and Xu, Dong and Shao, Ling},
  journal=PAMI,
  year={2022},
  publisher={IEEE}
}

@article{paszke2019pytorch,
  title={Pytorch: An imperative style, high-performance deep learning library},
  author={Paszke, Adam and Gross, Sam and Massa, Francisco and Lerer, Adam and Bradbury, James and Chanan, Gregory and Killeen, Trevor and Lin, Zeming and Gimelshein, Natalia and Antiga, Luca and others},
  journal=NIPS,
  volume={32},
  year={2019}
}

@article{wang2022pvt,
  title={Pvt v2: Improved baselines with pyramid vision transformer},
  author={Wang, Wenhai and Xie, Enze and Li, Xiang and Fan, Deng-Ping and Song, Kaitao and Liang, Ding and Lu, Tong and Luo, Ping and Shao, Ling},
  journal=CVM,
  volume={8},
  number={3},
  pages={415--424},
  year={2022},
  publisher={Springer}
}

@inproceedings{tan2019efficientnet,
  title={Efficientnet: Rethinking model scaling for convolutional neural networks},
  author={Tan, Mingxing and Le, Quoc},
  booktitle=ICML,
  pages={6105--6114},
  year={2019},
  organization={PMLR}
}

@article{21Fan_HybridLoss,
  title={Cognitive Vision Inspired Object Segmentation Metric and Loss Function},
  author={Fan, Deng-Ping and Ji, Ge-Peng and Qin, Xuebin and Cheng, Ming-Ming},
  journal={SCIENTIA SINICA Informationis},
  year={2021},
  doi={10.1360/SSI-2020-0370},
  publisher={Science China Press}
}

@inproceedings{bideau2016s,
  title={It’s moving! a probabilistic model for causal motion segmentation in moving camera videos},
  author={Bideau, Pia and Learned-Miller, Erik},
  booktitle=ECCV,
  pages={433--449},
  year={2016}
}

@inproceedings{lamdouar2020betrayed,
  title={Betrayed by motion: Camouflaged object discovery via motion segmentation},
  author={Lamdouar, Hala and Yang, Charig and Xie, Weidi and Zisserman, Andrew},
  booktitle=ACCV,
  year={2020}
}

@inproceedings{fan2017structure,
  author    = {Fan, Deng-Ping and Cheng, Ming-Ming and Liu, Yun and Li, Tao and Borji, Ali},
  title     = {{Structure-measure: A New Way to Evaluate Foreground Maps}},
  booktitle = ICCV,
  year      = {2017}
}

@inproceedings{margolin2014evaluate,
  title={How to evaluate foreground maps?},
  author={Margolin, Ran and Zelnik-Manor, Lihi and Tal, Ayellet},
  booktitle=CVPR,
  year={2014}
}

@inproceedings{cheng2022implicit,
  title={Implicit Motion Handling for Video Camouflaged Object Detection},
  author={Cheng, Xuelian and Xiong, Huan and Fan, Deng-Ping and Zhong, Yiran and Harandi, Mehrtash and Drummond, Tom and Ge, Zongyuan},
  booktitle=CVPR,
  year={2022}
}

@article{lidbetter2020search,
  title={Search and rescue in the face of uncertain threats},
  author={Lidbetter, Thomas},
  journal={European Journal of Operational Research},
  volume={285},
  number={3},
  pages={1153--1160},
  year={2020},
  publisher={Elsevier}
}

@article{wu2023medical,
  title={Medical sam adapter: Adapting segment anything model for medical image segmentation},
  author={Wu, Junde and Fu, Rao and Fang, Huihui and Liu, Yuanpei and Wang, Zhaowei and Xu, Yanwu and Jin, Yueming and Arbel, Tal},
  journal={arXiv preprint arXiv:2304.12620},
  year={2023}
}

@article{liu2019concealed,
  title={Concealed object detection for activate millimeter wave image},
  author={Liu, Ting and Zhao, Yao and Wei, Yunchao and Zhao, Yufeng and Wei, Shikui},
  journal={IEEE Transactions on Industrial Electronics},
  volume={66},
  number={12},
  pages={9909--9917},
  year={2019},
  publisher={IEEE}
}

@article{dosovitskiy2020image_transformer,
  title={An image is worth 16x16 words: Transformers for image recognition at scale},
  author={Dosovitskiy, Alexey and Beyer, Lucas and Kolesnikov, Alexander and Weissenborn, Dirk and Zhai, Xiaohua and Unterthiner, Thomas and Dehghani, Mostafa and Minderer, Matthias and Heigold, Georg and Gelly, Sylvain and others},
  journal={arXiv preprint arXiv:2010.11929},
  year={2020}
}

@inproceedings{fan2020pra,
  title={Pranet: Parallel reverse attention network for polyp segmentation},
  author={Fan, Deng-Ping and Ji, Ge-Peng and Zhou, Tao and Chen, Geng and Fu, Huazhu and Shen, Jianbing and Shao, Ling},
  booktitle={MICCAI},
  year={2020}
}

@article{fan2021concealed,
  title={Concealed Object Detection},
  author={Fan, Deng-Ping and Ji, Ge-Peng and Cheng, Ming-Ming and Shao, Ling},
  journal=PAMI,
  doi={10.1109/TPAMI.2021.3085766},
  year={2021}
}

@InProceedings{yang2021selfsupervised,
  title={Self-supervised Video Object Segmentation by Motion Grouping}, 
  author={Charig Yang and Hala Lamdouar and Erika Lu and Andrew Zisserman and Weidi Xie},
  booktitle=ICCV,
  year={2021}
}

@article{fan2018enhanced,
  title={Enhanced-alignment measure for binary foreground map evaluation},
  author={Fan, Deng-Ping and Gong, Cheng and Cao, Yang and Ren, Bo and Cheng, Ming-Ming and Borji, Ali},
  journal={arXiv preprint arXiv:1805.10421},
  year={2018}
}

@ARTICLE{Song2025BTDGNet,
  author={Song, Xiaogang and Zhang, Pengfei and Li, Xiaochang and Hei, Xinhong and Liu, Rongrong},
  journal=TMM, 
  title={BTDGNet: A Dual-Guided Camouflaged Object Detection Network Leveraging Boundary and Texture Information}, 
  year={2025},
  volume={27},
  number={},
  pages={9467-9477},
  doi={10.1109/TMM.2025.3613150}}

@ARTICLE{Zhou2024decouple,
  author={Zhou, Xiaofei and Wu, Zhicong and Cong, Runmin},
  journal=TMM, 
  title={Decoupling and Integration Network for Camouflaged Object Detection}, 
  year={2024},
  volume={26},
  number={},
  pages={7114-7129},
  doi={10.1109/TMM.2024.3360710}}

@ARTICLE{zhang2025referring,
  author={Zhang, Xuying and Yin, Bowen and Lin, Zheng and Hou, Qibin and Fan, Deng-Ping and Cheng, Ming-Ming},
  journal=PAMI, 
  title={Referring Camouflaged Object Detection}, 
  year={2025},
  volume={47},
  number={5},
  pages={3597-3610},
  doi={10.1109/TPAMI.2025.3532440}}

@article{taud2017multilayer,
  title={Multilayer Perceptron (MLP)},
  author={Taud, H and Mas, JF},
  journal={Geomatic Approaches for Modeling Land Change Scenarios},
  pages={451},
  year={2017},
  publisher={Springer}
}

@article{shukla2024comprehensive,
  title={A comprehensive and FAIR comparison between MLP and KAN representations for differential equations and operator networks},
  author={Shukla, Khemraj and Toscano, Juan Diego and Wang, Zhicheng and Zou, Zongren and Karniadakis, George Em},
  journal={Computer Methods in Applied Mechanics and Engineering},
  volume={431},
  pages={117290},
  year={2024},
  publisher={Elsevier}
}

@inproceedings{te2020edge,
  title={Edge-aware graph representation learning and reasoning for face parsing},
  author={Te, Gusi and Liu, Yinglu and Hu, Wei and Shi, Hailin and Mei, Tao},
  booktitle=ECCV,
  pages={258--274},
  year={2020},
  organization={Springer}
}

@article{Pang2024ZoomNeXt,
  author={Pang, Youwei and Zhao, Xiaoqi and Xiang, Tian-Zhu and Zhang, Lihe and Lu, Huchuan},
  journal=PAMI, 
  title={ZoomNeXt: A Unified Collaborative Pyramid Network for Camouflaged Object Detection}, 
  year={2024},
  volume={46},
  number={12},
  pages={9205-9220},
  doi={10.1109/TPAMI.2024.3417329}}

@article{gao2019res2net,
  title={Res2net: A new multi-scale backbone architecture},
  author={Gao, Shang-Hua and Cheng, Ming-Ming and Zhao, Kai and Zhang, Xin-Yu and Yang, Ming-Hsuan and Torr, Philip},
  journal=PAMI,
  volume={43},
  number={2},
  pages={652--662},
  year={2019},
  publisher={IEEE}
}

@ARTICLE{zhang2025emip,
  author={Zhang, Xin and Xiao, Tao and Ji, Ge-Peng and Wu, Xuan and Fu, Keren and Zhao, Qijun},
  journal=TIP, 
  title={Explicit Motion Handling and Interactive Prompting for Video Camouflaged Object Detection}, 
  year={2025},
  volume={34},
  number={},
  pages={2853-2866},
  doi={10.1109/TIP.2025.3565879}}

\end{document}